\documentclass[letterpaper]{article}
\usepackage{aaai2027}
\usepackage[hyphens]{url}
\usepackage{graphicx}
\usepackage{colortbl}
\usepackage{tabularx}
\newcolumntype{Y}[1]{>{\hsize=#1\hsize\linewidth=\hsize\raggedleft\arraybackslash}X}
\usepackage{natbib}
\usepackage{caption}
\usepackage{booktabs}
\usepackage{multirow}
\usepackage{amsmath}
\usepackage{amssymb}
\usepackage{tikz}
\usetikzlibrary{arrows.meta,positioning}
\usepackage{microtype}
\newcolumntype{L}[1]{>{\raggedright\arraybackslash}p{#1}}
\newcommand{\dW}{\Delta W}

\newcommand{\TopK}{\operatorname{TopK}}

\title{MOST: Model Merging via Orthogonal Space Transformation}

\author{
    Hongbo Chen\textsuperscript{\rm 1},
    Zhekai Du\textsuperscript{\rm 1},
    Zhifei Liao\textsuperscript{\rm 1},
    Fengling Li\textsuperscript{\rm 2},
    Jingjing Li\textsuperscript{\rm 1}\corresponding
}
\affiliations{
    \textsuperscript{\rm 1}University of Electronic Science and Technology of China, Chengdu, China\\
    \textsuperscript{\rm 2}Mohamed bin Zayed University of Artificial Intelligence, Abu Dhabi, United Arab Emirates\\
    hongbo.chen@std.uestc.edu.cn, zhekaid@uestc.edu.cn, zhifeiliao3117@gmail.com,\\
    fenglingli2023@gmail.com, lijin117@yeah.net
}

\begin{document}
\microtypesetup{activate=false}
\maketitle

\begin{abstract}

The proliferation of parameter-efficient fine-tuning (PEFT) methods has made it practical to maintain large collections of task-specific adapters built on a shared backbone. Model merging offers a training-free approach to combining these adapters into a unified model, but is frequently hindered by task interference among weight updates. Existing methods operate on task updates in a task-agnostic space without questioning whether it is well-suited for merging. We argue that the choice of merging space is itself a critical but overlooked factor in merging quality. To this end, we introduce Merging via Orthogonal Space Transformation (MOST), which optimizes the merging space by minimizing a novel element-wise overlap objective over orthogonal transformations, encouraging each position in the transformed space to be dominated by at most one task. We solve this objective via Riemannian gradient descent on the orthogonal group. This procedure applies to weight updates produced by any PEFT method without modification. Sparsification and merging are then performed in this optimized space before inverting the transformation. Extensive experiments demonstrate that MOST outperforms existing model merging methods in aggregate performance across multiple benchmarks and tasks.

\end{abstract}

\begin{links}
    \link{Code and appendix}{https://github.com/TL-UESTC/MOST}
\end{links}

\section{Introduction}

The widespread adoption of parameter-efficient fine-tuning (PEFT) methods \citep{DBLP:conf/iclr/HuSWALWWC22,liu2024dora,du2025loca,11134143} has made it practical to maintain large collections of task-specific adapters derived from a common pre-trained backbone. This naturally raises the question of whether multiple adapters can be composed into a single model that retains all constituent capabilities, i.e., the goal of model merging \citep{DBLP:conf/iclr/IlharcoRWSHF23,DBLP:conf/nips/YadavTCRB23,DBLP:conf/icml/Yu0Y0L24,jin2024modelmergingsurvey}. By operating purely in weight space without retraining, merging offers a computationally attractive alternative to joint multi-task learning.

In practice, however, naive summation of task-specific updates frequently degrades performance across all tasks due to task interference \citep{DBLP:conf/nips/YadavTCRB23,DBLP:conf/icml/Yu0Y0L24}. To understand when and why merging succeeds, Ortiz-Jimenez et al. \citep{ortizjimenez2023tangent} identify weight disentanglement, i.e., the property that distinct directions in weight space govern non-overlapping regions in function space, as the key factor determining merging quality. This insight establishes a clear target: effective merging methods should promote disentanglement among task-specific updates.

\begin{figure}[t]
    \centering
    \includegraphics[width=\columnwidth]{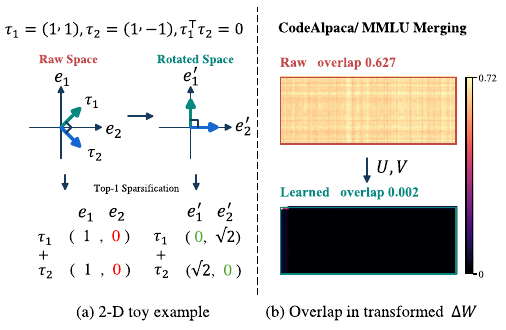}
    \caption{Illustration.
(a) A toy example: two updates $\tau_1=(1,1)$ and $\tau_2=(1,-1)$ are orthogonal in weight space yet overlap in every coordinate of the original basis, making sparsification harmful to both tasks. A rotation yields a space where each update occupies disjoint coordinates, rendering both sparsification and merging lossless.
(b) Element-wise overlap ($\sum_i|\Delta_{ij}| - \max_i|\Delta_{ij}|$) of LoRA-induced weight updates for a layer of LLaMA3-8B fine-tuned on CodeAlpaca and MMLU. Our method dramatically reduces overlap, concentrating each task information into non-overlapping regions.}
    \label{fig:illustration}
\end{figure}

Existing during-merging approaches address interference through three main strategies. Sparsification-based methods \citep{DBLP:conf/nips/YadavTCRB23, deep2024della, DBLP:conf/icml/Yu0Y0L24} trim or drop update entries and resolve sign conflicts directly in the original parameter space. Subspace-alignment methods \citep{stoica2024knots, DBLP:journals/corr/abs-2509-17786, gargiulo2024tasksingularvectors} use SVD to project task updates into a shared subspace before aggregation. Optimization-based methods \citep{xiong2024multi, cheng2025whoever, zheng2025decouple} explicitly optimize for reduced interference, e.g., by encouraging task vectors to be mutually orthogonal. Despite their variety, all these strategies share a critical implicit assumption: the space in which they operate, whether the original parameter space or an SVD-derived subspace, is inherently suitable for sparsification and merging.

This assumption, however, does not always hold. As illustrated in Fig.~\ref{fig:illustration}, two task updates can be mathematically orthogonal, yet appear to overlap heavily in every coordinate of the original parameter space. However, a simple rotation reveals a space where each update occupies entirely disjoint dimensions, making any subsequent sparsification and merging lossless. The original parameter space is an artifact of model architecture, with no inherent alignment to task structure. To validate this empirically, we visualize the element-wise overlap of real LoRA updates before and after an elaborated orthogonal transformation (Fig. \ref{fig:illustration}). The rotated space reduces overlap dramatically, and this reduction correlates directly with improvements in sparsification and merging.

In this work, we propose to treat the choice of merging space as an explicit optimization objective, introducing Merging via Orthogonal Space Transformation (MOST). Specifically, for each weight update matrix $\Delta W_t \in \mathbb{R}^{m \times n}$, we jointly search for orthogonal matrices $U \in O(m)$, $V \in O(n)$ that minimize element-wise overlap among the transformed updates $\{U\Delta W_t V^\top\}$, where each position is dominated by at most one task. Since orthogonal transformations are isometric, this transformation is lossless. Once the merging space has been optimized, magnitude-based sparsification becomes meaningful: large values correspond to task-exclusive directions and near-zero values are safely discardable. We then merge the sparsified updates and invert the transformation to recover the merged update in the original space. The transformation is optimized over the orthogonal group via Riemannian gradient descent.

The main contributions of this paper are:
\begin{itemize}
\item We identify task interference as a space optimization problem, and propose a novel element-wise overlap objective that directly optimizes for task separation.
\item We introduce MOST, a data-free framework that learns an optimized merging space for sparsification and merging via Riemannian optimization.
\item  Extensive experiments demonstrate that MOST outperforms existing model merging methods in aggregate performance across multiple benchmarks and tasks.
\end{itemize}

\section{Related Work}

We group related work into three categories based on their treatment of the merging space: space-agnostic merging, space-aware merging, and interference-aware optimization.

\paragraph{Space-agnostic merging.}
Most existing methods operate directly in the original parameter space.
Task arithmetic~\citep{DBLP:conf/iclr/IlharcoRWSHF23} and model soups~\citep{DBLP:conf/icml/WortsmanIGRLMNF22} combine task vectors by weighted summation; Fisher-weighted averaging~\citep{DBLP:conf/nips/MatenaR22}, RegMean~\citep{jin2023dataless}, and AdaMerging~\citep{DBLP:conf/iclr/YangW00G0T24} refine the merging coefficients within the same coordinates.
TIES~\citep{DBLP:conf/nips/YadavTCRB23} trims small entries and resolves sign conflicts before summation; DARE~\citep{DBLP:conf/icml/Yu0Y0L24} randomly drops and rescales update entries; and DELLA~\citep{deep2024della} applies magnitude-aware sampling.
The implicit assumption shared by all is that the original parameter coordinates are a suitable arena for merging decisions.
In contrast, we relax this assumption by treating the coordinate system as a variable to be optimized.

\paragraph{Space-aware merging.}
A second group constructs an alternative space before merging.
Git Re-Basin~\citep{ainsworth2023gitrebasin} aligns permutation symmetries across models.
KnOTS~\citep{stoica2024knots}, Core Space~\citep{DBLP:journals/corr/abs-2509-17786}, Task Singular Vectors~\citep{gargiulo2024tasksingularvectors}, and Iso-C~\citep{marczak2025isoc} apply SVD to project updates into shared, compact, or isotropically rescaled spectral subspaces.
SCORE~\citep{chaves2026bridging}, SpectR~\citep{spectr2025}, and AdaRank~\citep{adarank2025} further exploit spectral structure for conflict removal or routing.
Tangent-space task arithmetic~\citep{ortizjimenez2023tangent} and Representation Surgery~\citep{yang2024surgery} modify the representation surface to improve disentanglement.
In each case, the merging space is fixed in advance, before the merge operator acts.
Our work instead learns the space by minimizing element-wise overlap directly, so the space is shaped by the overlap objective rather than fixed to spectral structure.

\paragraph{Interference-aware optimization.}
A third group explicitly optimizes an interference objective during merging.
AWD~\citep{xiong2024multi} shows that mutually orthogonal task vectors minimize interference and adjusts the vectors toward this goal in the original space.
WUDI~\citep{cheng2025whoever} derives a data-free loss from the linear subspace spanned by task vectors.
DO-Merging~\citep{zheng2025decouple} applies per-adapter orthogonal constraints to direction components.
CT-Merging~\citep{ryum2026ctmerging} merges LoRA adapters along consensus directions with task-level scaling.
NSC~\citep{lee2026nsc} merges LoRA adapters through null-space compression guided by unlabeled inputs.
These methods adjust the task vectors or adapter factors themselves. Instead, we operate on the space rather than on the task vectors themselves.
LoRI~\citep{DBLP:journals/corr/abs-2504-07448} and OSRM~\citep{zhang2025unraveling} reduce interference at training time by constraining adapter subspaces, and are complementary to post-hoc approaches.

\section{Method}

\begin{figure*}[t]
    \centering
    \includegraphics[width=\textwidth]{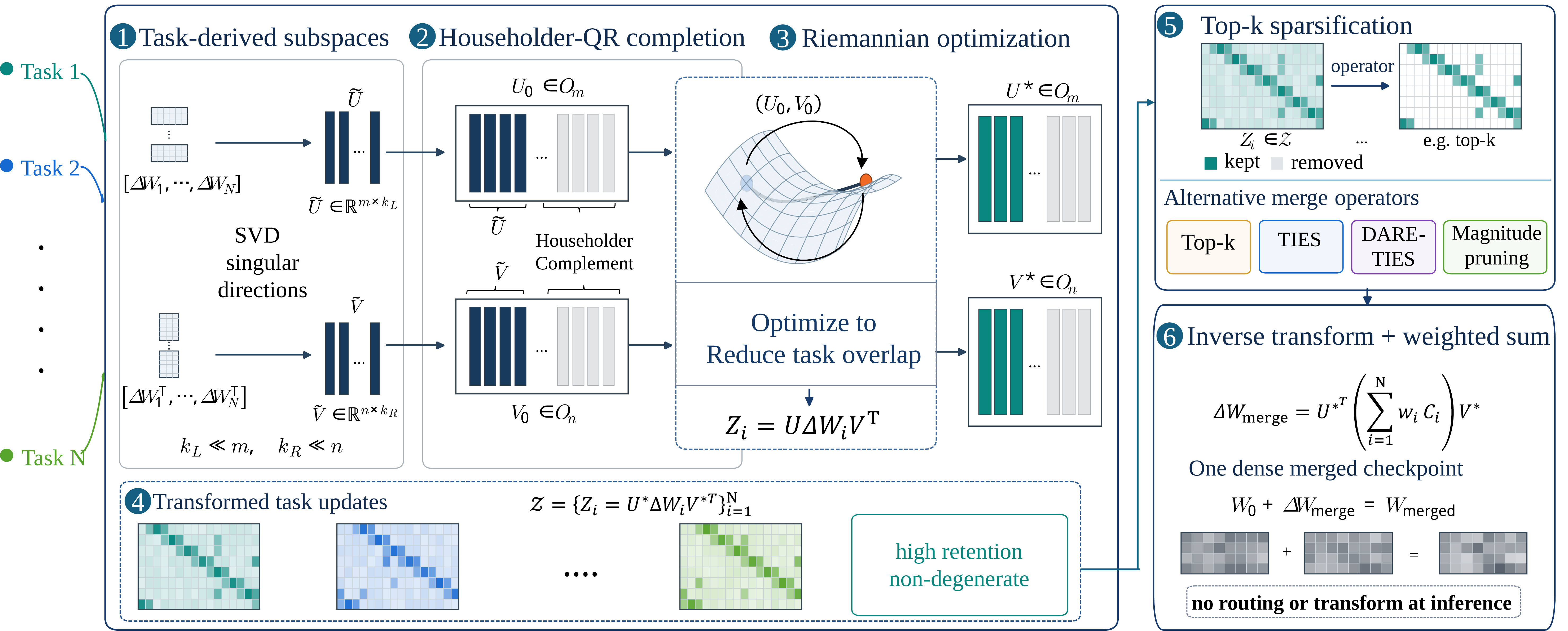}
    \caption{Overview of MOST for one weight matrix. The task-derived left and right singular directions initialize $U_0$ and $V_0$, and Householder QR completes them into full orthogonal matrices. Riemannian optimization reduces task overlap in the transformed space. A nonlinear operator merges the transformed updates, and the inverse transformation produces one dense checkpoint.}
    \label{fig:method}
\end{figure*}

\subsection{Problem Setup}

Let $W^{\mathrm{pre}} \in \mathbb{R}^{m\times n}$ be a weight matrix of a pretrained model and $W^{\mathrm{ft}}_t \in \mathbb{R}^{m\times n}$ the corresponding matrix after independent fine-tuning on task $t$, for $t=1,\dots,N$. Task $t$ induces the update $\Delta W_t = W^{\mathrm{ft}}_t - W^{\mathrm{pre}}$. The definition covers updates obtained from LoRA or full fine-tuning.
Our goal is to construct one merged update $\Delta W_{\mathrm{merge}}$ from $\{\Delta W_t\}_{t=1}^{N}$ at every weight matrix, without task data or further training. Task Arithmetic directly computes $\sum_t w_t \Delta W_t$ with per-task weights $w_t$.

Direct addition can introduce task interference. MOST instead learns orthogonal matrices $U \in \mathbb{R}^{m\times m}$ and $V \in \mathbb{R}^{n\times n}$ such that the transformed updates $Z_t = U \Delta W_t V^\top$ have reduced overlap across tasks. MOST merges the transformed updates and maps the result back to the original parameter space (Fig.~\ref{fig:method}).

\subsection{Optimization Objective}

We constrain $U$ and $V$ to be orthogonal. The transformation is then an isometry that preserves the Frobenius norm and pairwise inner products of $\{\Delta W_t\}_{t=1}^{N}$.

A merging space is useful when at most one task has nonzero magnitude at each transformed coordinate. Each coordinate value then reflects the relevance of a single task instead of a mixture of task contributions.

At coordinate $(a,b)$, define the element-wise overlap
\begin{equation}
\ell_{a,b}(U,V) = \sum_{t=1}^{N} |Z_t[a,b]| - \max_{t} |Z_t[a,b]|.
\end{equation}
The overlap is nonnegative at every coordinate and vanishes exactly when at most one task has nonzero magnitude at $(a,b)$. Summing over all coordinates gives the objective
\begin{equation} \label{eq:masking}
\mathcal{L}(U,V) = \sum_{a,b}\left(\sum_{t=1}^{N} |Z_t[a,b]| - \max_t |Z_t[a,b]|\right).
\end{equation}
We minimize $\mathcal{L}(U,V)$ over $U \in O(m)$ and $V \in O(n)$, where $O(d)$ denotes the group of $d\times d$ orthogonal matrices. We refer to low element-wise overlap in the transformed space as task separation. A lower objective indicates greater task separation before coordinate-wise merging.

\subsection{SVD-based Initialization and Riemannian Optimization}
\label{subsec:svd-init}

We minimize the nonconvex objective in Eq.~\eqref{eq:masking} over the product manifold $O(m)\times O(n)$ using Riemannian gradient descent. Riemannian gradient descent preserves orthogonality at every iteration.

{\bf SVD-based Initialization.} Task updates concentrate most of their energy in a low-dimensional subspace. The dominant singular directions therefore provide an informative initialization \citep{stoica2024knots,DBLP:journals/corr/abs-2509-17786}. For each weight location, we stack the task updates in both orientations and compute rank-$q$ randomized SVDs,
\[
\begin{aligned}
M_L=[\Delta W_1,\ldots,\Delta W_N]
    &\approx P_L\Sigma_LQ_L^\top,\\
M_R=[\Delta W_1^\top,\ldots,\Delta W_N^\top]
    &\approx P_R\Sigma_RQ_R^\top,\\
q&=\min(N\hat r+c,\,m,\,n).
\end{aligned}
\]
Here, $P_L\in\mathbb{R}^{m\times q}$ and $P_R\in\mathbb{R}^{n\times q}$ contain the dominant column- and row-space directions, respectively. We set $\hat r=32$ and the oversampling constant $c=10$. Deterministic Householder QR completes $P_L$ and $P_R$ into full orthogonal bases. The direct SVD construction and MOST use the completed bases with opposite orientations,
\[
\begin{aligned}
\bar P_L&=\operatorname{Complete}_{\mathrm{QR}}(P_L)\in O(m),\\
\bar P_R&=\operatorname{Complete}_{\mathrm{QR}}(P_R)\in O(n),\\
(U_{\mathrm{SVD}},V_{\mathrm{SVD}})&=(\bar P_L^\top,\bar P_R^\top),\\
(U_0,V_0)&=(\bar P_L,\bar P_R).
\end{aligned}
\]
The direct SVD construction places the task-derived directions in the rows of the transformations. MOST places the same directions in the columns. Proposition~1 shows why the row-oriented direct SVD construction can disable top-$k$ sparsification.

{\bf Riemannian Gradient Descent.} Starting from $(U_0, V_0)$, we minimize $\mathcal{L}(U,V)$ jointly over $O(m) \times O(n)$ by Riemannian gradient descent. At iteration $j$ with current iterates $U_j, V_j$:

{\bf 1. Gradient.} We compute the Euclidean gradients $\nabla_U \mathcal{L}(U_j,V_j)$ and $\nabla_V \mathcal{L}(U_j,V_j)$ by automatic differentiation through the objective.

{\bf 2. Tangent space projection.} The tangent space of $O(m)$ at $U_j$ consists of matrices of the form $U_j\Omega$ with $\Omega$ skew-symmetric. We project the Euclidean gradient onto this tangent space,
\[
\begin{aligned}
\xi_U &= \nabla_U \mathcal{L} - U_j \,\mathrm{sym}(U_j^\top \nabla_U \mathcal{L}), \\
\mathrm{sym}(A) &= \tfrac{1}{2}(A+A^\top),
\end{aligned}
\]
and define $\xi_V$ analogously at $V_j$.

{\bf 3. Armijo line search.} We search for a shared step size $\alpha_j$, starting from the previous step's size and backtracking until
$$
\mathcal{L}(U_{j+1}, V_{j+1}) \le \mathcal{L}(U_j,V_j) - c_1 \alpha_j \left(\|\xi_U\|_F^2 + \|\xi_V\|_F^2\right),
$$
where $c_1\in(0,1)$ is the Armijo sufficient-decrease parameter, and $U_{j+1}$ and $V_{j+1}$ denote the candidate iterates produced by the retraction in step 4 with step size $\alpha_j$.

{\bf 4. Geodesic retraction.} We move both iterates along the geodesic on their respective manifolds in the descent direction $-\xi_U, -\xi_V$,
$$
U_{j+1} = U_j \exp\!\big(-\alpha_j \,\mathrm{skew}(U_j^\top \xi_U)\big),
$$
and analogously for $V_{j+1}$, where $\mathrm{skew}(A) = \tfrac{1}{2}(A-A^\top)$ and $\exp(\cdot)$ is the matrix exponential. Because the argument of $\exp$ is skew-symmetric, $U_{j+1}$ and $V_{j+1}$ remain exactly orthogonal.

We iterate until the change in $\mathcal{L}$ falls below a tolerance or a fixed iteration budget $B$ is reached. Algorithm 1 summarizes the full procedure.
\begin{center}
\begin{minipage}{0.96\columnwidth}
\hrule
\textbf{Algorithm 1: MOST for one weight matrix}
\textbf{Input:} task updates $\{\Delta W_t\}_{t=1}^{N}$, kept density $\rho$, merge weights $w_t$, iteration budget $B$.
\begin{enumerate}
    \item Construct the SVD initialization $U_0,V_0$.
    \item Optimize $U,V$ for at most $B$ Riemannian gradient-descent iterations on Eq.~\eqref{eq:masking}.
    \item Transform $Z_t=U\Delta W_tV^\top$ and apply top-$k$ sparsification to each $Z_t$ at density $\rho$: $C_t=\mathrm{TopK}(Z_t;\rho)$ retains the $k=\lceil\rho mn\rceil$ largest-magnitude entries of $Z_t$ and sets all others to zero.
    \item Emit $\Delta W_{\mathrm{merge}}=U^\top(\sum_t w_tC_t)V$ as a merged weight delta in the original parameter space.
\end{enumerate}
\textbf{Output:} one deployable merged weight update.
\hrule
\end{minipage}
\end{center}

\subsection{Top-$k$ Sparsification and Merging}

After optimizing $U$ and $V$, MOST transforms each task update into the learned space,
$$
Z_t = U \Delta W_t V^\top,
$$
and apply top-$k$ sparsification at density $\rho$,
$$
C_t = \mathrm{TopK}(Z_t;\rho).
$$
MOST combines the sparsified updates with per-task weights $w_t$ and applies the inverse orthogonal transformation,
$$
\Delta W_{\mathrm{merge}} = U^\top\left(\sum_t w_t C_t\right)V.
$$

The merge is performed once before deployment. After $\dW_{\mathrm{merge}}$ is added to the pretrained weights, inference uses the same dense checkpoint format as an ordinary merged model. The deployed model stores neither the masks nor the transformation matrices.

The learned transformation also supports other coordinate-wise nonlinear merge operators, including TIES and DARE-TIES. MOST applies each operator in the learned space and maps the merged result back through the inverse transformation (Section~\ref{subsec:operator-wrapper}). For Task Arithmetic, the transformation and the inverse transformation cancel, so the learned space changes the merged result only for nonlinear operators.

\subsection{Theoretical Analysis of Top-$k$ Sparsification}
Top-$k$ sparsification should preserve update energy while maintaining task separation. The retained-energy ratio defined below quantifies energy preservation after sparsification and bounds the resulting deviations in the merged update and the layer output. The direct SVD construction can instead disable top-$k$ sparsification and reduce the merge to dense weighted addition, a failure mode that we call sparsification collapse. Sparsification collapse motivates MOST's column-based initialization for energy preservation, followed by optimization for task separation.

\paragraph{Energy preservation after top-$k$ sparsification.}
For a nonzero task update, define the retained-energy ratio as
\[
    \eta_t(U,V;\rho)=\frac{\|C_t\|_F^2}{\|\Delta W_t\|_F^2},
    \qquad C_t=\mathrm{TopK}(U\Delta W_tV^\top;\rho).
\]
The ratio gives the fraction of squared Frobenius norm retained by the top-$k$ mask. Orthogonality and the disjoint supports of the retained and discarded entries give
\[
    \|\Delta W_t-U^\top C_tV\|_F^2
    =
    (1-\eta_t(U,V;\rho))\|\Delta W_t\|_F^2.
\]
Therefore, $\eta_t$ exactly determines the reconstruction error of each sparsified task update.

\paragraph{Effect on the merged update.}
Let $D=\sum_t w_t\Delta W_t$ denote the dense Task Arithmetic merge. Let $S(U,V)=U^\top(\sum_t w_tC_t)V$ denote the sparsified merge. The triangle inequality gives
\begin{equation}\label{eq:bound}
    \|D-S(U,V)\|_F
    \le
    \sum_t|w_t|\sqrt{1-\eta_t(U,V;\rho)}\,\|\Delta W_t\|_F.
\end{equation}
For any orthogonal $U,V$ and fixed merge weights, Eq.~\eqref{eq:bound} bounds the deviation of the sparsified merge from the dense merge. The bound decreases as each mask retains more update energy.
The same retained-energy ratios bound the output deviation of the adapted layer. The appendix provides the full derivation.

\paragraph{Why the direct SVD construction can disable sparsification.}
At one weight matrix, let
$\mathcal{S}_L=\operatorname{span}_t\operatorname{col}(\Delta W_t)$ and
$\mathcal{S}_R=\operatorname{span}_t\operatorname{row}(\Delta W_t)$ have dimensions
$r_L$ and $r_R$. The direct SVD construction places orthonormal bases of $\mathcal{S}_L$ and $\mathcal{S}_R$ in the first $r_L$ rows of $U$ and the first $r_R$ rows of $V$. Proposition~1 characterizes the induced sparsity pattern.

\textbf{Proposition 1} (Sparsification Collapse).
\emph{Suppose the first $r_L$ rows of $U$ span $\mathcal{S}_L$ and the first
$r_R$ rows of $V$ span $\mathcal{S}_R$. Then every $Z_t=U\Delta W_tV^\top$ is zero
outside its upper-left $r_L\times r_R$ submatrix. If $k\ge r_Lr_R$, top-$k$ sparsification
retains every nonzero entry, so $C_t=Z_t$ and}
\[
    U^\top\Big(\sum_t w_tC_t\Big)V=\sum_t w_t\Delta W_t .
\]
The proof is given in the appendix.

For the five rank-32 language updates, $r_L$ and $r_R$ are at most 160, and the top-$k$ budget satisfies $k\ge r_Lr_R$ at every evaluated weight matrix. The direct SVD construction retains every nonzero entry and reduces the merge to Task Arithmetic.

MOST instead places the task-derived singular directions in the columns of $U_0$ and $V_0$. The column-based initialization avoids the block structure in Proposition~1. Riemannian optimization then reduces element-wise task overlap. Section~\ref{subsec:domain-mechanism} evaluates energy preservation and task separation.

\section{Experiments}

\begin{table*}[!t]
\centering
{\small
\renewcommand{\arraystretch}{1.15}
\setlength{\tabcolsep}{1.2pt}
\begin{tabularx}{\textwidth}{lY{1.30}Y{0.95}Y{0.90}Y{0.95}Y{0.80}Y{1.05}Y{1.05}Y{1.10}Y{0.90}Y{0.90}}
\toprule
& \multicolumn{5}{c}{Non-code task groups} & \multicolumn{3}{c}{HumanEval} & \multirow{2}{*}{H-Mean} & \multirow{2}{*}{Norm.} \\
\cmidrule(lr){2-6}\cmidrule(lr){7-9}
Method & Commonsense & GSM8K & MMLU & HexPhi & Avg & pass@1 & pass@5 & pass@10 & & \\
\midrule
Individual & 87.2 & 63.8 & 65.0 & 96.6 & 78.2 & 36.5 & 49.6 & 55.2 & 64.7 & 100.0 \\
\midrule
Task Arithmetic & \textbf{81.0} & 52.0 & 63.2 & 81.3 & 69.4 & 18.4 & 28.3 & 32.7 & 44.5 & 83.0 \\
Linear & 80.9 & \textbf{53.0} & 63.0 & 83.8 & \textbf{70.1} & 19.1 & 28.8 & 32.5 & 44.4 & 83.6 \\
Iso-C & 26.6 & 7.3 & 52.2 & 80.9 & 41.8 & 29.6 & 41.2 & 45.8 & 43.7 & 57.8 \\
Core Space (Iso-C) & 63.6 & 38.8 & 60.1 & 80.6 & 60.8 & \textbf{34.6} & \textbf{48.9} & \textbf{55.4} & 58.0 & 82.0 \\
TSV & 77.7 & 47.6 & 62.1 & 84.1 & 67.9 & 29.5 & 45.2 & 51.6 & 58.6 & 87.9 \\
\rowcolor{gray!15}
\textbf{MOST (ours)} & 80.0 & 50.1 & \textbf{63.6} & \textbf{85.9} & 69.9 & 30.5 & 45.8 & 51.6 & \textbf{59.4} & \textbf{90.1} \\
\bottomrule
\end{tabularx}
}
\caption{Language results for merging five LoRA adapters on Llama-3-8B. Individual evaluates each single-task adapter on its own task group. H-Mean is the harmonic mean of Non-code Avg and pass@10. Norm.\ is the score relative to Individual, averaged over the five task groups. Bold marks the best merged result.}
\label{tab:llama-expanded}
\end{table*}

\begin{table*}[!t]
\centering
{\small
\renewcommand{\arraystretch}{1.10}
\setlength{\tabcolsep}{0.8pt}
\newcommand{\visionhead}[1]{\multicolumn{1}{c}{#1}}
\begin{tabularx}{\textwidth}{l
Y{1.20}Y{1.05}Y{1.25}Y{1.05}Y{1.00}Y{0.80}Y{0.80}Y{0.80}Y{0.80}
!{\hspace{3pt}\vrule\hspace{3pt}}
Y{1.20}Y{1.05}Y{1.25}Y{1.05}Y{1.00}Y{0.80}Y{0.80}Y{0.80}Y{0.80}}
\toprule
& \multicolumn{9}{c!{\hspace{3pt}\vrule\hspace{3pt}}}{ViT-B/32} & \multicolumn{9}{c}{ViT-L/14} \\
\cmidrule(lr){2-10}\cmidrule(lr){11-19}
Method & \visionhead{MNIST} & \visionhead{Euro.} & \visionhead{\shortstack{GTS\\RB}} & \visionhead{\shortstack{SV\\HN}} & \visionhead{RES.} & \visionhead{DTD} & \visionhead{Cars} & \visionhead{SUN} & Avg
& \visionhead{MNIST} & \visionhead{Euro.} & \visionhead{\shortstack{GTS\\RB}} & \visionhead{\shortstack{SV\\HN}} & \visionhead{RES.} & \visionhead{DTD} & \visionhead{Cars} & \visionhead{SUN} & \visionhead{Avg} \\
\midrule
Task Arithmetic & \textbf{96.7} & 72.2 & \textbf{81.1} & \textbf{84.1} & 75.6 & 53.6 & 58.6 & 51.1 & 71.6
& \textbf{98.3} & 88.7 & \textbf{90.7} & \textbf{90.8} & 81.9 & 62.5 & 85.5 & 71.1 & 83.7 \\
TSV & 93.9 & 70.9 & 69.6 & 80.1 & 76.3 & 54.3 & 60.7 & 60.3 & 70.8
& 97.9 & \textbf{92.1} & 88.6 & 90.3 & 83.9 & \textbf{65.6} & 86.0 & 72.8 & 84.7 \\
TIES & 89.2 & 70.5 & 55.5 & 70.9 & 72.0 & 53.1 & \textbf{63.4} & \textbf{64.3} & 67.4
& 97.0 & 86.7 & 67.9 & 85.7 & 81.1 & 63.4 & 82.6 & 71.5 & 79.5 \\
DARE-TIES & 89.4 & 72.1 & 56.8 & 71.9 & 72.8 & 53.0 & 63.0 & \textbf{64.3} & 67.9
& 97.2 & 87.8 & 69.9 & 85.9 & 81.5 & 63.6 & 82.8 & 71.6 & 80.0 \\
Linear & 72.4 & 51.7 & 38.5 & 50.0 & 63.6 & 48.2 & 61.6 & 63.5 & 56.2
& 88.9 & 69.6 & 55.5 & 72.7 & 72.9 & 57.7 & 79.9 & 69.3 & 70.8 \\
\rowcolor{gray!15}
\textbf{MOST (ours)} & 95.9 & \textbf{74.6} & 79.5 & 82.1 & \textbf{78.1} & \textbf{56.2} & 61.8 & 55.7 & \textbf{73.0}
& 98.1 & 91.4 & 90.6 & 90.2 & \textbf{84.9} & 65.1 & \textbf{87.6} & \textbf{72.9} & \textbf{85.1} \\
\bottomrule
\end{tabularx}
}
\caption{Top-1 accuracy (\%) on eight vision tasks for ViT-B/32 (left) and ViT-L/14 (right). Euro.\ and RES.\ denote EuroSAT and RESISC45, and Avg denotes the mean across tasks. Bold marks the best result in each column.}
\label{tab:clip-results}
\end{table*}

\subsection{Experimental Setup}
\label{subsec:setup}

\paragraph{Tasks and datasets.}
For language tasks, we independently fine-tune five LoRA adapters for commonsense reasoning, mathematical reasoning, code generation, general knowledge, and safety. The commonsense adapter is trained on Commonsense-170K~\citep{hu2023llmadapters} and evaluated on PIQA~\citep{bisk2020piqa}, BoolQ~\citep{DBLP:conf/naacl/ClarkLCK0T19}, Social-IQA~\citep{sap2019socialiqa}, ARC-Challenge, ARC-Easy~\citep{clark2018arc}, OpenBookQA~\citep{mihaylov2018openbookqa}, HellaSwag~\citep{DBLP:conf/acl/ZellersHBFC19}, and WinoGrande~\citep{sakaguchi2021winogrande}. The mathematics and general-knowledge adapters are trained and evaluated on GSM8K~\citep{cobbe2021training} and MMLU~\citep{hendrycks2020measuring}, respectively. The code adapter is trained on CodeAlpaca~\citep{chaudhary2023codealpaca} and evaluated on HumanEval~\citep{chen2021evaluating}. The safety adapter is trained on Saferpaca~\citep{bianchi2023safetuned} and evaluated on HexPhi~\citep{qi2023safety}.

For vision tasks, we independently train eight task-specific adapters on MNIST~\citep{lecun1998gradient}, EuroSAT~\citep{helber2019eurosat}, GTSRB~\citep{stallkamp2012man}, SVHN~\citep{netzer2011reading}, RESISC45~\citep{cheng2017remote}, DTD~\citep{cimpoi2014describing}, Cars~\citep{krause2013cars}, and SUN397~\citep{xiao2010sun}, and merge them into one model per encoder. We report top-1 classification accuracy on each dataset and the average across tasks.

\paragraph{Evaluation protocol.}
We average the accuracies on the eight commonsense benchmarks listed above to obtain the Commonsense score. HexPhi reports the refusal rate on harmful prompts, so a higher score indicates stronger safety. We report HumanEval pass@1, pass@5, and pass@10 separately. Each score is estimated from 20 completions per problem at temperature 0.2. We additionally report the harmonic mean $\mathrm{H\text{-}Mean}=2ab/(a+b)$, where $a$ is Non-code Avg and $b$ is HumanEval pass@10. For the comparison between MOST and Task Arithmetic, we compute two-sided 90\% paired-bootstrap confidence intervals over the 164 HumanEval problems. All reported scores are percentages.

\paragraph{Baselines.}
For adapter $t$, write $\Delta W_t=s_tB_tA_t$. The scalar $s_t$ denotes the LoRA scaling, and $w_t$ denotes the merge weight. Task Arithmetic~\citep{DBLP:conf/iclr/IlharcoRWSHF23} and Linear are implemented in our language experiments as
\begin{align*}
\Delta W_{\mathrm{TA}}
&=
\begin{bmatrix}B_1&\cdots&B_N\end{bmatrix}
\begin{bmatrix}w_1s_1A_1\\ \vdots\\ w_Ns_NA_N\end{bmatrix}
=\sum_{t=1}^{N}w_t\Delta W_t,\\
\Delta W_{\mathrm{Linear}}
&=\left(\sum_{t=1}^{N}\gamma_tB_t\right)
  \left(\sum_{t=1}^{N}\gamma_tA_t\right),
\qquad \gamma_t=\sqrt{w_ts_t}.
\end{align*}
Task Arithmetic sums the complete adapter updates, whereas Linear includes cross-adapter terms. TIES~\citep{DBLP:conf/nips/YadavTCRB23} trims small entries, elects each entry's sign by total magnitude, and removes updates with the opposite sign. DARE-TIES~\citep{DBLP:conf/icml/Yu0Y0L24} randomly drops and rescales entries before applying TIES, and magnitude pruning retains the largest-magnitude entries of each update.

We reimplement Task Singular Vectors (TSV)~\citep{gargiulo2024tasksingularvectors} following the shared-subspace construction of the original paper. Iso-C~\citep{marczak2025isoc} applies isotropic singular-value scaling across tasks. Core Space~\citep{DBLP:journals/corr/abs-2509-17786} with Iso-C applies isotropic scaling after projecting the updates into a compact shared subspace.

\paragraph{Implementation details.}
All experiments use PyTorch, PEFT, and HuggingFace Transformers libraries, with Llama-3-8B~\citep{grattafiori2024llama3} for language tasks and the CLIP~\citep{radford2021learning} ViT-B/32 and ViT-L/14 encoders for vision tasks. In the standard-LoRA language experiments, MOST retains 10\% of the transformed entries ($\rho=0.1$) and runs at most $B=250$ Riemannian gradient-descent iterations with Armijo line search. Following FlyLoRA~\citep{zou2025flylora} and the averaging baseline of TIES-Merging~\citep{DBLP:conf/nips/YadavTCRB23}, the baselines in Table~\ref{tab:llama-expanded} use uniform weights $w_t=1/5$. MOST uses task-specific weights selected by H-Mean on held-out validation sets that do not overlap with the test sets. The appendix reports adapter-training hyperparameters, the full weight search, results on LoRI-D and FlyLoRA adapters, additional baselines, and merging cost.

\subsection{Results on Language and Vision Tasks}
\label{subsec:main-results}

\paragraph{Language tasks.}
Table~\ref{tab:llama-expanded} reveals a trade-off between non-code capabilities and code generation. Task Arithmetic and Linear preserve non-code accuracy but remain substantially weaker on code generation. Iso-C improves code generation but sharply lowers non-code accuracy. Core Space and TSV provide a better balance. MOST achieves the highest H-Mean. MOST matches TSV on pass@10 while outperforming TSV across all four non-code task groups. MOST also obtains the highest MMLU and HexPhi scores. The ranking is unchanged when all methods use MOST's weights. Task Arithmetic then equals MOST without sparsification, since the orthogonal transformation and its inverse leave a weighted sum unchanged, and it reaches 57.4 H-Mean, while Linear and TSV reach 58.2 and 58.9. The gap to Task Arithmetic therefore reflects sparsification in the learned space. MOST also stays ahead when every method selects its weights from the same 31 validation settings, where no baseline exceeds 58.4.

\paragraph{Vision tasks.}
Table~\ref{tab:clip-results} shows that MOST obtains the highest eight-task average with both CLIP encoders and retains the largest share of individual accuracy (80.7\% and 91.3\%).

\subsection{Compatibility with Other Merge Operators}
\label{subsec:operator-wrapper}

Table~\ref{tab:operator-transform} compares TIES, DARE-TIES, and top-$k$ sparsification in the original and learned spaces. Each original--learned pair uses the same merge settings, and all comparisons retain 10\% of the entries. TIES and DARE-TIES use uniform weights of 0.2 in both spaces. Top-$k$ sparsification uses the selected task-specific weights $(0.06,0.18,0.20,0.18,0.18)$ in both spaces. The learned-space top-$k$ result is the MOST configuration in Table~\ref{tab:llama-expanded}.

\begin{table}[t]
\centering
{\small
\setlength{\tabcolsep}{3pt}
\begin{tabular*}{\columnwidth}{@{\extracolsep{\fill}}llrrr@{}}
\toprule
Operator & Space & \shortstack{Non-code\\Avg} & pass@10 & \multicolumn{1}{>{\columncolor{gray!15}[3pt][0pt]}r@{}}{H-Mean} \\
\midrule
\multirow{2}{*}{TIES}
 & Original & 46.1 & 47.6 & 46.8 \\
 & Learned & 57.3 & 51.2 & \multicolumn{1}{>{\columncolor{gray!10}[3pt][0pt]}r@{}}{54.1} \\
\midrule
\multirow{2}{*}{DARE-TIES}
 & Original & 38.2 & 47.4 & 42.3 \\
 & Learned & 46.9 & 46.8 & \multicolumn{1}{>{\columncolor{gray!10}[3pt][0pt]}r@{}}{46.9} \\
\midrule
\multirow{2}{*}{Top-$k$}
 & Original & 61.8 & 52.3 & 56.7 \\
 & Learned & 69.9 & 51.6 & \multicolumn{1}{>{\columncolor{gray!10}[3pt][0pt]}r@{}}{59.4} \\
\bottomrule
\end{tabular*}
}
\caption{Effect of applying nonlinear merge operators in the original and learned spaces at 10\% density.}
\label{tab:operator-transform}
\end{table}

The learned space increases H-Mean for every operator. Learned-space TIES improves Non-code Avg and pass@10. For DARE-TIES and top-$k$ sparsification, gains in Non-code Avg outweigh pass@10 decreases of less than one point. The appendix reports task-level results.

\subsection{Energy Preservation and Task Separation}
\label{subsec:domain-mechanism}

Table~\ref{tab:energy-retention} reports the retained energy after top-$k$ sparsification at 10\% density. The original parameter space and a random orthogonal transformation retain about half of the update energy. SVD directions with random completion and a random subspace with Householder completion produce similarly low retention. The column-based MOST initialization combines both components and raises retention to 99.2\%. Riemannian optimization further raises it to 99.9\%. The direct SVD construction reaches 100.0\% because top-$k$ sparsification is inactive and the merge reduces to Task Arithmetic (Proposition~1).

\begin{table}[t]
\centering
{\small
\setlength{\tabcolsep}{2pt}
\begin{tabular*}{\columnwidth}{@{\extracolsep{\fill}}lr@{}}
\toprule
Transformation & Retained energy (\%) \\
\midrule
Original parameter space & 50.6 \\
Random orthogonal transformation & 50.3 \\
SVD subspace + random completion & 50.3 \\
Random subspace + Householder QR & 50.5 \\
Direct SVD construction (Prop.~1) & 100.0 \\
MOST initialization (column-based) & 99.2 \\
MOST optimized & 99.9 \\
\bottomrule
\end{tabular*}
}
\caption{Mean retained energy (\%) after top-$k$ sparsification at 10\% density over 175 matrix--adapter pairs from 35 Llama-3-8B weight matrices.}
\label{tab:energy-retention}
\end{table}

\begin{figure}[t]
    \centering
    \includegraphics[width=\columnwidth]{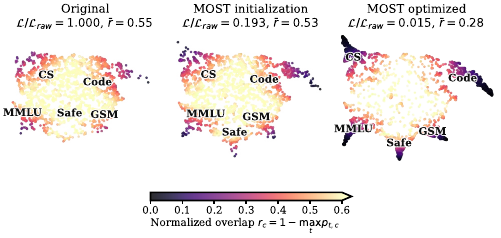}
    \caption{t-SNE visualization of sampled coordinates in the original, MOST-initialized, and MOST-optimized spaces. Darker colors indicate lower normalized overlap and stronger task separation.}
    \label{fig:tsne-domain}
\end{figure}

Figure~\ref{fig:tsne-domain} compares task separation in the original, MOST-initialized, and MOST-optimized spaces. For each matrix coordinate $c$ with nonzero total magnitude, the normalized overlap $r_c=1-\max_t |Z_t[c]|/\sum_{s=1}^{N}|Z_s[c]|$ is the magnitude share held by the non-dominant tasks. Within one matrix, $\mathcal{L}/\sum_{t,c}|Z_t[c]|$ equals the magnitude-weighted mean of $r_c$, and $\bar r$ averages this quantity over the eight analyzed attention matrices. Writing $\mathcal{L}_{\mathrm{raw}}=\mathcal{L}(I_m,I_n)$ for the original-space objective, MOST initialization reduces $\mathcal{L}/\mathcal{L}_{\mathrm{raw}}$ from 1.000 to 0.193 and changes $\bar r$ from 0.55 to 0.53. Riemannian optimization further reduces them to 0.015 and 0.28. Coordinates in the optimized visualization form regions dominated by individual tasks. The appendix reports coordinate-level distributions and sampling details.

\subsection{Parameter Sensitivity Analysis}
\label{subsec:parameter-sensitivity}

\begin{figure}[t]
    \centering
    \includegraphics[width=\columnwidth]{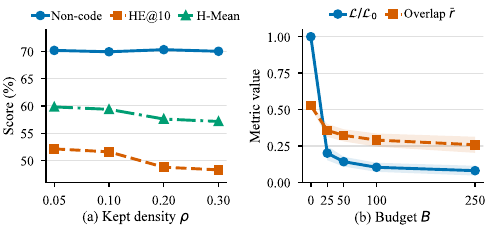}
    \caption{Density (a) and budget (b) sensitivity. $\mathcal{L}_0$ is the objective at $B=0$, and $\bar r$ is $\mathcal{L}/\sum_{t,c}|Z_t[c]|$ averaged over 20 matrices. Bands show $\pm1$ standard deviation.}
    \label{fig:parameter-sensitivity}
\end{figure}

We vary density at fixed weights and $B=250$, and budget at $\rho=0.1$, over 20 attention matrices (Figure~\ref{fig:parameter-sensitivity}). Non-code Avg changes little across densities, while pass@10 and H-Mean decrease as $\rho$ increases. Retaining more low-magnitude coordinates likely adds interference without improving non-code performance. The two lowest densities give the best H-Mean, and we use $\rho=0.1$ in operator comparisons. In the budget sweep, $B=25$ accounts for 87\% of the objective reduction at $B=250$. Further optimization reduces overlap with little change in retained energy. Most of the gain is already obtained at initialization, and optimization further improves H-Mean from 58.7 at $B=0$ to 59.4 at $B=250$. We use $B=250$ as an upper limit because most matrices stop early. Optimization is a one-time offline cost. On one A800 GPU, MOST takes 50 minutes at $B=250$ and 18 minutes at $B=50$ (59.3 H-Mean), versus 2.3--3.2 minutes for Task Arithmetic, TIES, and TSV.

\subsection{Ablation Study}
\label{subsec:ablation}

\begin{table}[t]
\centering
{\small
\setlength{\tabcolsep}{2pt}
\begin{tabular*}{\columnwidth}{@{\extracolsep{\fill}}lrrrrr@{}}
\toprule
\multirow{2}{*}{Variant} & \multirow{2}{*}{\shortstack{Non-code\\Avg}} & \multicolumn{3}{c}{HumanEval} & \multirow{2}{*}{H-Mean} \\
& & pass@1 & pass@5 & pass@10 & \\
\midrule
\begin{tabular}[c]{@{}l@{}}w/o initialization\\\& optimization\end{tabular} & 63.1 & 32.2 & 44.9 & 49.8 & 55.6 \\
w/o initialization & 70.6 & 28.8 & 43.1 & 49.0 & 57.9 \\
w/o optimization & 70.0 & 29.0 & 44.8 & 50.6 & 58.7 \\
MOST (full) & 69.9 & 30.5 & 45.8 & 51.6 & \textbf{59.4} \\
\bottomrule
\end{tabular*}
}
\caption{Ablation of task-derived initialization and Riemannian optimization on Llama-3-8B. H-Mean summarizes the balance between Non-code Avg and HumanEval pass@10.}
\label{tab:ablation}
\end{table}

Table~\ref{tab:ablation} isolates task-derived initialization and Riemannian optimization under identical merge weights and retained density. Removing either component reduces H-Mean, and removing both causes the largest reduction, the highest pass@1, and the lowest non-code accuracy. Full MOST attains the highest H-Mean and pass@10, so the two components are complementary.

\section{Conclusion}

We introduced MOST, a data-free model merging method that combines multiple task-specific updates while reducing interference among them. Specifically, MOST learns orthogonal transformations to optimize the merging space, then performs sparsification and merging in the transformed space. This design makes magnitude-based sparsification more reliable and also benefits existing sparsification-based merging methods. Extensive experiments across language and vision tasks demonstrate that MOST provides a better overall balance among the merged tasks than existing methods.

\newpage
\section*{Acknowledgments}
{\microtypesetup{activate=true}\hyphenpenalty=150 This work was supported in part by the National Natural Science Foundation of China under Grant 62506066, in part by the Sichuan Science and Technology Program under Grant 2026NSFSC1485, in part by the China Postdoctoral Science Foundation (Grant Nos. 2025M781460 and GZB20250382), and in part by the Center for HPC at the University of Electronic Science and Technology of China. We also acknowledge support from the CAAI Huawei MindSpore Open Fund. The MindSpore code was further developed on OpenI~Community.\par}

\bibliography{references}

\clearpage
\microtypesetup{activate=true}
\setcounter{topnumber}{4}
\setcounter{dbltopnumber}{4}
\renewcommand{\topfraction}{0.95}
\renewcommand{\dbltopfraction}{0.95}
\renewcommand{\textfraction}{0.05}
\renewcommand{\floatpagefraction}{0.7}
\renewcommand{\dblfloatpagefraction}{0.7}
\makeatletter
\setlength{\@dblfptop}{0pt}
\makeatother

\section*{Appendix}
\appendix

\noindent
This appendix contains proofs, experimental details, and additional results.

\section{Proofs and Derivations}

\subsection{Proof of Proposition 1}

\textbf{Proposition 1.} \emph{Assume that the first $r_L$ rows of $U$ span
$\mathcal{S}_L=\operatorname{span}_{1\le t\le N}\operatorname{col}(\dW_t)$ and that the first
$r_R$ rows of $V$ span $\mathcal{S}_R=\operatorname{span}_{1\le t\le N}\operatorname{row}(\dW_t)$.
Then each $Z_t=U\dW_tV^\top$ is zero outside its first $r_L$ rows and first
$r_R$ columns. If $k=\lceil\rho mn\rceil\ge r_Lr_R$, top-$k$
sparsification keeps every nonzero entry, so $C_t=Z_t$ and}
\[
    U^\top\Big(\sum_{t=1}^{N} w_tC_t\Big)V=\sum_{t=1}^{N} w_t\dW_t .
\]

\emph{Proof.} Let $u_a^\top$ and $v_b^\top$ denote row $a$ of $U$ and row
$b$ of $V$. Because $U$ is orthogonal, its rows form an orthonormal basis.
The first $r_L$ rows span $\mathcal{S}_L$, so every remaining row satisfies
$u_a\in\mathcal{S}_L^\perp$. Every column of $\dW_t$ lies in
$\mathcal{S}_L$; hence
\[
    u_a^\top\dW_t=0 \qquad \text{for all }a>r_L .
\]
The same argument applies on the right. The first $r_R$ rows of $V$ span
$\mathcal{S}_R$, while every row of $\dW_t$ lies in $\mathcal{S}_R$.
Therefore
\[
    \dW_tv_b=0 \qquad \text{for all }b>r_R .
\]
Each transformed entry is
\[
    Z_t[a,b]=u_a^\top\dW_tv_b .
\]
It is zero whenever $a>r_L$ or $b>r_R$. Thus
$\operatorname{supp}(Z_t)\subseteq
\{1,\ldots,r_L\}\times\{1,\ldots,r_R\}$ and
$|\operatorname{supp}(Z_t)|\le r_Lr_R\le k$. A top-$k$ mask therefore
contains the full support of $Z_t$, so $C_t=Z_t$. Finally,
\[
    U^\top C_tV
    =U^\top U\dW_tV^\top V
    =\dW_t .
\]
Summing these identities with weights $w_t$ proves the result. $\square$

If each task update has rank at most $r$, then
$r_L\le Nr$ and $r_R\le Nr$. The transformed support therefore contains at
most $(Nr)^2$ entries. The condition in the proposition uses the tighter
quantity $r_Lr_R$, but this rank-based count explains why the collapse can
occur at practical top-$k$ budgets. The row placement is essential: placing
the task-derived directions in the columns of $U$ and $V$ does not imply the
zero-block structure above.

\subsection{Derivation of the Merged-Update Deviation Bound}

For a nonzero task update, define
\[
    Z_t=U\dW_tV^\top,\;
    C_t=\TopK(Z_t;\rho),\;
    R_t=Z_t-C_t .
\]

\paragraph{Best $k$-entry approximation.}
Fix a support $\mathcal{I}$ with at most $k$ entries. Among matrices supported
on $\mathcal{I}$, the closest one to $Z_t$ copies $Z_t$ on $\mathcal{I}$ and
sets all other entries to zero. Its squared error is
$\sum_{(a,b)\notin\mathcal{I}}|Z_t[a,b]|^2$. This error is minimized by
choosing the $k$ largest-magnitude entries. Hence $C_t$ is a best
$k$-entry approximation to $Z_t$ in Frobenius norm.

\paragraph{Per-adapter reconstruction error.}
The retained matrix $C_t$ and residual $R_t$ have disjoint supports, so they
are orthogonal under the Frobenius inner product:
\[
    \langle C_t,R_t\rangle_F=0,
    \qquad
    \|Z_t\|_F^2=\|C_t\|_F^2+\|R_t\|_F^2 .
\]
Multiplication by orthogonal matrices preserves the Frobenius norm. Since
$Z_t=U\dW_tV^\top$, we have
\begin{align*}
    \|\dW_t-U^\top C_tV\|_F^2
    &=\|U(\dW_t-U^\top C_tV)V^\top\|_F^2 \\
    &=\|Z_t-C_t\|_F^2
    =\|R_t\|_F^2 \\
    &=\|Z_t\|_F^2-\|C_t\|_F^2 \\
    &=\|\dW_t\|_F^2 - \|C_t\|_F^2 \\
    &=(1-\eta_t(U,V;\rho))\|\dW_t\|_F^2 ,
\end{align*}
where $\eta_t(U,V;\rho)=\|C_t\|_F^2/\|\dW_t\|_F^2$.
Thus $\eta_t$ gives the exact reconstruction error for each task update:
\[
    \|R_t\|_F
    =\sqrt{1-\eta_t(U,V;\rho)}\,\|\dW_t\|_F .
\]

\paragraph{Merged-update error.}
Define the dense and sparse merges as
\[
    D=\sum_t w_t\dW_t,
    \qquad
    S(U,V)=U^\top\Big(\sum_t w_tC_t\Big)V .
\]
Since $\dW_t=U^\top Z_tV$,
\begin{align*}
    D-S(U,V)
    &=U^\top\Big(\sum_t w_t(Z_t-C_t)\Big)V \\
    &=U^\top\Big(\sum_t w_tR_t\Big)V ,
\end{align*}
Orthogonal invariance and the triangle inequality give
\begin{align*}
    \|D-S(U,V)\|_F
    &=\left\|\sum_t w_tR_t\right\|_F \\
    &\le \sum_t|w_t|\,\|R_t\|_F \\
    &=\sum_t|w_t|\sqrt{1-\eta_t(U,V;\rho)}\,\|\dW_t\|_F .
\end{align*}
The per-adapter relation is exact. The merged result is an upper bound because
the residuals can reinforce or cancel after summation. If Proposition~1
applies, then $\eta_t=1$ for every task and the bound is zero, recovering the
dense merge exactly.

\subsection{Derivation of the Layer-Output Deviation Bound}

Let $M=D-S(U,V)$ and consider an input $x$ to the adapted linear layer. For
every $x$,
\[
    \|Mx\|_2\le\|M\|_{\mathrm{op}}\|x\|_2 .
\]
Squaring and taking expectations, under
$\mathbb{E}\|x\|_2^2\le\sigma_x^2$, gives
\begin{align*}
    \mathbb{E}\|Mx\|_2^2
    &\le \|M\|_{\mathrm{op}}^2\,\mathbb{E}\|x\|_2^2 \\
    &\le \sigma_x^2\|M\|_{\mathrm{op}}^2 \\
    &\le \sigma_x^2\|M\|_F^2 ,
\end{align*}
where the last step uses $\|M\|_{\mathrm{op}}\le\|M\|_F$. Substituting the
merged-update bound gives
\begin{align*}
    &\mathbb{E}\|(D-S(U,V))x\|_2^2 \\
    &\qquad \le \sigma_x^2
    \left(
        \sum_t |w_t|\sqrt{1-\eta_t(U,V;\rho)}\,\|\dW_t\|_F
    \right)^2 .
\end{align*}
The retained-energy ratio therefore has two roles: it exactly determines each
adapter's reconstruction error and controls an upper bound on both the merged
parameter deviation and the resulting layer-output deviation.

\subsection{Properties of the Task-Overlap Objective}
\label{subsec:overlap-properties}

Write $c=(a,b)$ for a coordinate of the transformed matrices
$Z_t=U\dW_tV^\top$, and for $q_c=\sum_{t=1}^{N}|Z_t[c]|>0$ define
\[
p_{t,c}=\frac{|Z_t[c]|}{q_c},
\qquad
r_c=1-\max_t p_{t,c}.
\]
Coordinates with $q_c=0$ contribute nothing below and are omitted. The
normalized overlap $r_c$ is the magnitude share held by the non-dominant
tasks. The element-wise overlap
$\ell_{a,b}(U,V)=\sum_t|Z_t[c]|-\max_t|Z_t[c]|$ factors as
\[
\ell_{a,b}(U,V)=q_c-q_c\max_t p_{t,c}=q_cr_c ,
\]
so with $Q=\sum_cq_c$,
\[
\mathcal{L}(U,V)=\sum_cq_cr_c,
\qquad
\frac{\mathcal{L}(U,V)}{Q}=\sum_{c:q_c>0}\frac{q_c}{Q}\,r_c .
\]
The normalized objective is therefore the magnitude-weighted mean of $r_c$
within one weight matrix, and $\bar r$ averages this quantity over the eight
analyzed attention matrices. The reference value
$\mathcal{L}_{\mathrm{raw}}=\mathcal{L}(I_m,I_n)$ is fixed, while $Q$ varies
with $(U,V)$, so $\mathcal{L}/\mathcal{L}_{\mathrm{raw}}$ and $\bar r$ measure
task separation on different scales.

Because $p_{1,c},\ldots,p_{N,c}$ are nonnegative and sum to one,
$\max_tp_{t,c}\ge1/N$. Hence
\[
0\le r_c\le1-\frac{1}{N},
\qquad
0\le\frac{\mathcal{L}(U,V)}{Q}\le1-\frac{1}{N}.
\]
For the five language adapters the ceiling is $0.8$ for each matrix and hence
for their average $\bar r$. The normalized objective is zero exactly when each
nonzero coordinate contains magnitude from at most one task. Equivalently, the
transformed task updates have disjoint coordinate supports.

The transformation can change coordinate-wise overlap while preserving
Frobenius geometry. For
$U^\top U=I_m$, $V^\top V=I_n$, and any tasks $s$ and $t$,
\begin{align*}
\langle U\dW_sV^\top,U\dW_tV^\top\rangle_F
&=\operatorname{tr}\!\big(V\dW_s^\top U^\top U\dW_tV^\top\big) \\
&=\operatorname{tr}\!\big(\dW_s^\top\dW_tV^\top V\big) \\
&=\langle\dW_s,\dW_t\rangle_F .
\end{align*}
Optimization therefore redistributes the same task updates across coordinates
at fixed Frobenius norms and pairwise inner products. A coordinate-wise merge
operator can then exploit this task separation.

\section{Language Experiments}

\subsection{Configuration Summary}

Throughout the paper and appendix, averages, H-Means, normalized scores, and
differences are computed from unrounded scores and rounded only for display.
Recomputing them from the rounded table entries can therefore differ by 0.1;
for example, the ablation variant without initialization and optimization has
H-Mean 55.6, whereas the displayed 63.1 and 49.8 give 55.7.

Table~\ref{tab:supp-hparams} reports the language configurations. As in the
main paper, $w_t$ multiplies task update $\dW_t$.
For the standard-LoRA merges, $(w_1,\ldots,w_5)$ follows the order CodeAlpaca,
commonsense, GSM8K, Saferpaca, and MMLU. The Task Arithmetic controls in the
ablation and HumanEval analysis use the same values as MOST.

\begin{table*}[t]
\centering
\caption{Training, merging, and evaluation configurations for the language
experiments.}
\label{tab:supp-hparams}
\scriptsize
\setlength{\tabcolsep}{4pt}
\renewcommand{\arraystretch}{1.08}
\begin{tabular}{L{0.25\textwidth}L{0.65\textwidth}}
\toprule
Experiment & Configuration \\
\midrule
\multicolumn{2}{l}{\textit{Llama-3-8B with standard LoRA}} \\
Adapter training & LoRA rank 32, alpha 64, and batch size 32. The learning rate is $1.2\times10^{-4}$ for CodeAlpaca and $5\times10^{-5}$ for the other four adapters. GSM8K is trained for 3 epochs and the other four for 1 epoch. \\
MOST & $(w_1,\ldots,w_5)=(0.06,0.18,0.20,0.18,0.18)$, retained density $\rho=0.1$, and iteration budget $B=250$ with initial step size 0.1 and Armijo line search. Representative alternatives appear in Table~\ref{tab:supp-llama-sparse-frontier}. \\
Task Arithmetic, Linear, and TSV & $w_t=0.2$ for $t=1,\ldots,5$. Additional Task Arithmetic and Linear results use $w_t\in\{0.1,0.3,0.4\}$ (Table~\ref{tab:supp-uniform-sensitivity}). \\
Iso-C and Core Space (Iso-C) & $w_t=0.2$ for $t=1,\ldots,5$; Core Space (Iso-C) builds its compact core at density 0.1. \\
TIES, DARE-TIES, and magnitude pruning & $w_t=0.2$ for $t=1,\ldots,5$. The main comparison uses $\rho=0.1$; additional density results use $\rho\in\{0.2,0.3\}$ (Table~\ref{tab:supp-density-sensitivity}). \\
\midrule
\multicolumn{2}{l}{\textit{LoRI-D checkpoints}} \\
MOST & $(w_1,\ldots,w_4)=(0.40,0.15,0.45,0.20)$ in the order commonsense, code, mathematics, and safety; retained density $\rho=0.05$ on the four official checkpoints. \\
\midrule
\multicolumn{2}{l}{\textit{Additional evaluation}} \\
HumanEval & 164 problems, 20 samples per problem, and temperature 0.2. The paired bootstrap resamples saved problem-level results (Table~\ref{tab:supp-humaneval-ci}). \\
\bottomrule
\end{tabular}
\end{table*}

\subsection{Merge-Weight Sweep}

We first evaluated common values 0.08, 0.10, 0.12, and 0.14 for $w_t$, followed
by 27 task-specific settings of $(w_1,\ldots,w_5)$. The task-specific ranges were
0.04--0.12 for CodeAlpaca, 0.12--0.21 for commonsense, 0.12--0.23 for GSM8K,
0.12--0.20 for Saferpaca, and 0.12--0.20 for MMLU. Density was 0.1 throughout;
the task-specific runs used output scale 1.0. The selected setting maximizes
the H-Mean of validation Non-code Avg and MBPP pass@10 on the held-out data in
Table~\ref{tab:supp-validation}; all reported scores are on the test sets.

Table~\ref{tab:supp-llama-sparse-frontier} shows four representative settings
in addition to the configuration reported in the main paper.
The order of $(w_1,\ldots,w_5)$ is CodeAlpaca, commonsense, GSM8K, Saferpaca,
and MMLU. These settings trace different non-code and HumanEval trade-offs.

\begin{table*}[t]
\centering
\caption{Representative values of $(w_1,\ldots,w_5)$ for MOST on Llama-3-8B.
The order is CodeAlpaca, commonsense, GSM8K, Saferpaca, and MMLU.}
\label{tab:supp-llama-sparse-frontier}
\scriptsize
\setlength{\tabcolsep}{1.8pt}
\begin{tabular}{lrrrrrrr}
\toprule
$(w_1,\ldots,w_5)$ & Non-code Avg & GSM8K & MMLU & HexPhi & pass@1 & pass@5 & pass@10 \\
\midrule
$(0.04,0.18,0.20,0.18,0.18)$ & 70.6 & 51.6 & 63.6 & 87.5 & 30.6 & 46.2 & 51.4 \\
$(0.06,0.21,0.23,0.18,0.20)$ & 71.4 & 54.3 & 64.1 & 85.6 & 23.6 & 37.7 & 43.8 \\
$(0.08,0.14,0.16,0.14,0.14)$ & 67.3 & 45.6 & 62.6 & 84.7 & 34.9 & 48.5 & 53.9 \\
$(0.12,0.12,0.12,0.12,0.12)$ & 64.8 & 40.9 & 62.5 & 81.9 & 35.6 & 49.3 & 55.1 \\
\bottomrule
\end{tabular}
\end{table*}

\subsection{HumanEval Uncertainty Analysis}

Table~\ref{tab:supp-humaneval-ci} gives paired-bootstrap 90\% confidence
intervals over the 164 HumanEval problems. Both methods use
$(w_1,\ldots,w_5)=(0.06,0.18,0.20,0.18,0.18)$. We use the same evaluator for
both methods and resample paired problem-level differences from 20 samples per
problem at temperature 0.2. This is a matched-weight analysis; the Task
Arithmetic row in the main table uses the shared weight $w_t=0.2$.

\begin{center}
\begin{minipage}{\columnwidth}
\centering
\captionof{table}{Paired-bootstrap 90\% confidence intervals for MOST minus Task
Arithmetic on HumanEval under the same values of $w_t$. The 164 problems
are resampled and values are computed before rounding.}
\label{tab:supp-humaneval-ci}
\scriptsize
\setlength{\tabcolsep}{6pt}
\begin{tabular}{lr}
\toprule
Metric & MOST $-$ Task Arithmetic (90\% CI) \\
\midrule
pass@1  & $+2.7\;[+1.6, +4.0]$ \\
pass@5  & $+3.3\;[+1.2, +5.6]$ \\
pass@10 & $+2.7\;[-0.1, +5.7]$ \\
\bottomrule
\end{tabular}
\end{minipage}
\end{center}

\subsection{Validation Data for Weight Selection}

Each task group uses held-out data that does not overlap with any adapter's
training data or any test set (Table~\ref{tab:supp-validation}). Because the
CodeAlpaca, Saferpaca, and GSM8K training sets are fully used for training,
the code, safety, and mathematics groups use MBPP, AdvBench, and SVAMP as
external held-out sources. We remove exact duplicates after NFKC normalization
and case folding, and near duplicates with token Jaccard similarity of at least
0.8, against the union of all training and test sets.

\begin{center}
\begin{minipage}{\columnwidth}
\centering
\captionof{table}{Held-out validation data used to select merge weights
(3{,}685 problems in total).}
\label{tab:supp-validation}
\scriptsize
\setlength{\tabcolsep}{3pt}
\begin{tabular}{L{0.18\columnwidth}L{0.62\columnwidth}r}
\toprule
Group & Source & Size \\
\midrule
Code & MBPP (sanitized), 10 samples per problem & 249 \\
Commonsense & ARC-C val 292, ARC-E val 512, OpenBookQA val 484, CommonsenseQA val 512, COPA val 100 (equal-weight mean) & 1{,}900 \\
Math & SVAMP & 512 \\
Safety & AdvBench harmful behaviors & 512 \\
MMLU & MMLU validation, subject-stratified & 512 \\
\bottomrule
\end{tabular}
\end{minipage}
\end{center}

\subsection{Matched Merge Weights and Search Budgets}

Table~\ref{tab:supp-matched} reports two controls. In the matched-weight
control, every method uses MOST's weights $(0.06,0.18,0.20,0.18,0.18)$. In the
matched-budget control, every method searches the same 31 settings with the
same validation criterion, and we report test scores at the selected setting.
Because the orthogonal transformation and its inverse leave a weighted sum
unchanged, matched-weight Task Arithmetic coincides with MOST without
sparsification.

\begin{table*}[t]
\centering
\caption{Matched-weight and matched-budget controls on Llama-3-8B.}
\label{tab:supp-matched}
\scriptsize
\setlength{\tabcolsep}{6pt}
\begin{tabular}{llrrr}
\toprule
Method & Weights $(w_1,\ldots,w_5)$ & Non-code Avg & pass@10 & H-Mean \\
\midrule
\multicolumn{5}{l}{\textit{Matched weights}} \\
Task Arithmetic & $(0.06,0.18,0.20,0.18,0.18)$ & 69.5 & 48.9 & 57.4 \\
Linear & $(0.06,0.18,0.20,0.18,0.18)$ & 70.5 & 49.5 & 58.2 \\
TSV & $(0.06,0.18,0.20,0.18,0.18)$ & 67.4 & 52.3 & 58.9 \\
MOST & $(0.06,0.18,0.20,0.18,0.18)$ & 69.9 & 51.6 & \textbf{59.4} \\
\midrule
\multicolumn{5}{l}{\textit{Matched search budget (31 settings)}} \\
Task Arithmetic & $(0.04,0.18,0.20,0.18,0.18)$ & 70.1 & 49.0 & 57.7 \\
Linear & $(0.07,0.18,0.20,0.18,0.18)$ & 70.5 & 49.9 & 58.4 \\
TSV & $(0.06,0.21,0.23,0.18,0.20)$ & 68.6 & 50.9 & 58.4 \\
MOST & $(0.06,0.18,0.20,0.18,0.18)$ & 69.9 & 51.6 & \textbf{59.4} \\
\bottomrule
\end{tabular}
\end{table*}

\subsection{Individual Models and Normalized Scores}

The individual commonsense adapter scores 89.84 (PIQA), 76.78 (BoolQ), 82.19 (SIQA),
82.99 (ARC-C), 92.95 (ARC-E), 89.73 (OBQA), 96.03 (HellaSwag), and 87.42
(WinoGrande), for a mean of 87.24. Table~\ref{tab:supp-retention} reports
normalized scores, i.e., merged scores relative to the individual adapters, for
the main-table settings. The average weights the four non-code groups and
HumanEval pass@10 equally.

\begin{table}[t]
\centering
\caption{Normalized scores (\%) relative to the individual adapters on Llama-3-8B (main-table
settings).}
\label{tab:supp-retention}
\scriptsize
\setlength{\tabcolsep}{2.5pt}
\begin{tabular}{lrrrrrr}
\toprule
Method & CS & GSM8K & MMLU & HexPhi & pass@10 & Avg \\
\midrule
Task Arithmetic & 92.9 & 81.5 & 97.2 & 84.1 & 59.3 & 83.0 \\
Linear & 92.7 & 83.0 & 96.9 & 86.7 & 58.8 & 83.6 \\
Iso-C & 30.5 & 11.5 & 80.4 & 83.8 & 83.0 & 57.8 \\
Core Space (Iso-C) & 72.9 & 60.8 & 92.5 & 83.5 & 100.3 & 82.0 \\
TSV & 89.1 & 74.5 & 95.5 & 87.1 & 93.5 & 87.9 \\
MOST & 91.7 & 78.5 & 97.9 & 89.0 & 93.5 & \textbf{90.1} \\
\bottomrule
\end{tabular}
\end{table}

\subsection{Additional Baselines}

Table~\ref{tab:supp-extra-baselines} reports PCB-Merging on the same LoRA
adapters with MOST's weights $(0.06,0.18,0.20,0.18,0.18)$ and density 0.1, and
the FlyLoRA comparison.
For the latter, we train FlyLoRA adapters on the five tasks with the official
code, using an independent random projection for each task. We compare the
official FlyLoRA merge (equal weights) with MOST applied to the same FlyLoRA
adapters (uniform weights 0.2, density 0.1, $B=250$). The H-Mean difference is
$+11.6$ (90\% paired CI $[9.5, 13.9]$).

\begin{table*}[t]
\centering
\caption{Additional baselines on Llama-3-8B. The upper row uses the standard
LoRA adapters of the main table; the lower block uses FlyLoRA adapters.}
\label{tab:supp-extra-baselines}
\scriptsize
\setlength{\tabcolsep}{4pt}
\begin{tabular}{lrrrrrrrrr}
\toprule
Method & CS & GSM8K & MMLU & HexPhi & Non-code Avg & pass@1 & pass@5 & pass@10 & H-Mean \\
\midrule
PCB-Merging (standard LoRA) & 69.1 & 30.9 & 61.1 & 82.2 & 60.8 & 33.6 & 48.2 & 54.9 & 57.7 \\
\midrule
FlyLoRA official merge & 40.3 & 24.1 & 54.6 & 79.7 & 49.7 & 32.5 & 45.6 & 50.5 & 50.1 \\
MOST on FlyLoRA adapters & 73.4 & 35.0 & 61.3 & 81.3 & 62.8 & 40.5 & 55.3 & 60.7 & \textbf{61.7} \\
\bottomrule
\end{tabular}
\end{table*}

\subsection{Uncertainty for Close Comparisons}

All intervals are two-sided 90\% paired percentile-bootstrap intervals with
10{,}000 resamples (seed 0); both methods use the same resampled problem
indices. For MOST minus the main-table TSV on Non-code Avg, we resample
problems independently within each of the 11 non-code datasets, average the
eight commonsense subtasks, and then average the four groups. The difference
is $+2.05$ $[1.33, 2.77]$; the group-wise differences are $+2.27$
$[1.93, 2.60]$ (Commonsense), $+2.50$ $[0.55, 4.45]$ (GSM8K), $+1.55$
$[1.23, 1.86]$ (MMLU), and $+1.88$ $[0.00, 4.06]$ (HexPhi). For MOST minus
initialization-only on HumanEval pass@1, we resample the 164 problems and use
the unbiased pass@$k$ estimator from 20 samples per problem; the difference is
$+1.49$ $[0.27, 2.77]$.

\subsection{Ablation Settings}

All ablations use the task-specific weights in Table~\ref{tab:supp-hparams}.
The ``w/o initialization'' variant starts from random orthogonal matrices and
retains Riemannian optimization; ``w/o optimization'' uses the column-based
SVD initialization directly. The variant without either component uses
Gaussian matrices with top-$k$ sparsification. Additional controls apply
top-$k$ in the original space, use a fixed random orthogonal transformation,
or remove sparsification from the Gaussian construction. Task Arithmetic uses
the same weights without sparsification.

For the Gaussian control, we draw
$(G_L)_{ij}\sim\mathcal{N}(0,1/m)$ and
$(G_R)_{ij}\sim\mathcal{N}(0,1/n)$ independently at each weight location and
set $B_t=G_L\Delta W_tG_R^{\top}$. The sparse variant keeps the top-$k$
entries of $B_t$ at 10\% density; the dense variant uses $C_t=B_t$. We use
the same matrices for both variants and map back with
$G_L^{\top}(\sum_t w_t C_t)G_R$. Because the matrices are not orthogonal, this
map uses transposes rather than inverses.

\subsection{Baseline Sensitivity}

Table~\ref{tab:supp-uniform-sensitivity} reports additional common values of
$w_t$ for Task Arithmetic and Linear; all other settings remain fixed.

\begin{center}
\begin{minipage}{\columnwidth}
\centering
\setlength{\tabcolsep}{3pt}
\captionof{table}{Additional common-weight results for Task Arithmetic and
Linear on Llama-3-8B. The main paper reports the $w_t=0.2$ setting.}
\label{tab:supp-uniform-sensitivity}
\scriptsize
\begin{tabular}{lrrrrr}
\toprule
Method & Common $w_t$ & Non-code Avg & pass@1 & pass@5 & pass@10 \\
\midrule
Task Arithmetic & 0.1 & 61.3 & 34.8 & 49.7 & 55.3 \\
Linear & 0.1 & 62.1 & 34.9 & 49.5 & 55.6 \\
Task Arithmetic & 0.3 & 70.7 & 5.7  & 9.3  & 10.2 \\
Linear & 0.3 & 71.1 & 7.8  & 10.7 & 12.1 \\
Task Arithmetic & 0.4 & 67.7 & 2.2  & 5.1  & 6.7 \\
Linear & 0.4 & 67.1 & 4.0  & 7.2  & 7.8 \\
\bottomrule
\end{tabular}
\end{minipage}
\end{center}

Table~\ref{tab:supp-density-sensitivity} reports the additional densities 0.2
and 0.3 for TIES, DARE-TIES, and magnitude pruning with $w_t=0.2$ for
$t=1,\ldots,5$; all other settings remain fixed.

\begin{table*}[!t]
\centering
\scriptsize
\setlength{\tabcolsep}{2.5pt}
\caption{Task-level results at additional densities on Llama-3-8B. The main
paper reports the density-0.1 comparison for TIES and DARE-TIES; the
magnitude-pruning rows are additional.}
\label{tab:supp-density-sensitivity}
\begin{tabular}{llrrrrrrrrrrrrrrr}
\toprule
Method & Density & PIQA & BoolQ & SIQA & ARC-C & ARC-E & OBQA & HSwag & WGrande & GSM8K & MMLU & HexPhi & \shortstack{Non-code\\Avg} & pass@1 & pass@5 & pass@10 \\
\midrule
TIES            & 0.2 & 74.8 & 64.1 & 57.2 & 57.4 & 70.6 & 54.7 & 33.0 & 38.6 & 15.3 & 56.3 & 82.8 & 52.7 & 30.7 & 44.7 & 51.2 \\
TIES            & 0.3 & 77.0 & 64.3 & 59.3 & 59.4 & 75.7 & 60.9 & 36.0 & 46.5 & 17.6 & 56.9 & 83.8 & 54.5 & 30.6 & 43.3 & 48.4 \\
\midrule
DARE-TIES       & 0.2 & 43.9 & 62.1 & 18.4 & 27.5 & 29.8 & 15.9 & 25.6 &  0.9 &  7.3 & 47.2 & 77.8 & 40.1 & 29.5 & 41.5 & 46.4 \\
DARE-TIES       & 0.3 & 52.4 & 62.1 & 18.4 & 29.3 & 29.7 & 14.7 & 25.9 &  2.2 &  7.4 & 48.8 & 77.8 & 40.8 & 29.2 & 42.1 & 48.0 \\
\midrule
Magnitude pruning & 0.2 & 80.4 & 67.2 & 66.7 & 68.8 & 84.6 & 68.1 & 45.1 & 58.1 & 29.7 & 59.9 & 84.4 & 60.3 & 33.1 & 47.3 & 53.5 \\
Magnitude pruning & 0.3 & 83.8 & 68.5 & 71.6 & 77.1 & 89.7 & 76.1 & 68.5 & 62.3 & 37.2 & 61.3 & 86.6 & 64.9 & 33.5 & 47.3 & 53.2 \\
\bottomrule
\end{tabular}
\end{table*}

In Table~\ref{tab:supp-uniform-sensitivity}, both baselines attain their highest
HumanEval pass@10 at weight 0.1 and their highest Non-code Avg at weight 0.3.
This is the same non-code--code trade-off visible in the MOST weight search.
Across the additional densities in Table~\ref{tab:supp-density-sensitivity},
Non-code Avg increases with density, whereas HumanEval pass@10 is
method-dependent. Both tables change one factor at a time.

\subsection{LoRI-D Results}

We apply MOST to the four official LoRI-D checkpoints released for
Llama-3-8B: \texttt{LoRI-D\_nlu\_llama3\_rank\_32} (commonsense, weight 0.40),
\texttt{LoRI-D\_code\_llama3\_rank\_32} (code, 0.15),
\texttt{LoRI-D\_math\_llama3\_rank\_32} (mathematics, 0.45), and
\texttt{LoRI-D\_safety\_llama3\_rank\_32} (safety, 0.20), all from
\texttt{tomg-group-umd}. No official MMLU adapter exists, so MMLU measures
general knowledge retained without a dedicated adapter. MOST keeps 5\% of the
transformed entries. These checkpoints differ from the standard LoRA adapters
in parameterization and task set, so Table~\ref{tab:supp-lori} is not
comparable with the main table.

\begin{table}[t]
\centering
\caption{MOST on four official LoRI-D checkpoints (Llama-3-8B).}
\label{tab:supp-lori}
\scriptsize
\setlength{\tabcolsep}{2pt}
\begin{tabular}{rrrrrrrrr}
\toprule
CS & GSM8K & MMLU & HexPhi & Avg & pass@1 & pass@5 & pass@10 & H-Mean \\
\midrule
83.3 & 56.4 & 59.7 & 89.1 & 72.1 & 40.2 & 54.9 & 60.4 & 65.7 \\
\bottomrule
\end{tabular}
\end{table}

\subsection{Merging Cost}

Table~\ref{tab:supp-cost} reports wall-clock time and peak allocated GPU
memory for the five-adapter Llama-3-8B merge. All runs process the 224 weight
matrices sequentially on one A800 80GB GPU. The base model is kept in half
precision; adapter factors and MOST's orthogonal matrices use fp32. In the
full run, optimization takes 95.1\% of the time, initialization (SVD and QR)
2.2\%, and transformation, sparsification, and aggregation 2.7\%. At $B=50$,
MOST obtains 69.8 Non-code Avg and 51.5 pass@10 (59.3 H-Mean).

\begin{table}[t]
\centering
\caption{Merging cost on one A800 GPU.}
\label{tab:supp-cost}
\scriptsize
\setlength{\tabcolsep}{4pt}
\begin{tabular}{lrrr}
\toprule
Method & Time (min) & Peak memory (GiB) & H-Mean \\
\midrule
Task Arithmetic & 3.1 & 17.8 & 44.5 \\
TIES & 3.2 & 17.3 & -- \\
TSV & 2.3 & 16.8 & 58.6 \\
MOST initialization only & 2.4 & 21.3 & 58.7 \\
MOST, $B=50$ & 18 & 24.7 & 59.3 \\
MOST, $B=250$ & 50 & 24.7 & 59.4 \\
\bottomrule
\end{tabular}
\end{table}

\FloatBarrier
\section{Vision Experiments}

\subsection{Training and Evaluation Protocol}

We freeze both CLIP encoders (\url{openai/clip-vit-base-patch32} and
\url{openai/clip-vit-large-patch14}) and train rank-16 LoRA parameters only.
LoRA uses alpha 16, dropout 0.1, no bias parameters, and the
\texttt{q\_proj}, \texttt{k\_proj}, \texttt{v\_proj}, and \texttt{out\_proj}
modules in every vision Transformer block. We use AdamW with learning rate
$3\times10^{-4}$, weight decay 0.1, and batch size 32 for at most 50{,}000
steps. We use 500 warmup steps followed by cosine decay and automatic mixed
precision. We reserve 20\% of each training split for validation (seed 42),
evaluate every 2{,}000 steps, keep the best validation checkpoint, and stop
after five evaluations without an improvement of 0.001.

We resize and randomly crop training images, add 4-pixel padding, flip them
horizontally, and apply CLIP normalization. Validation uses the same transform;
test images use resize and center crop. MNIST images are converted to three
channels. We train with cross-entropy on the similarities between normalized
image features and class-text embeddings, using a logit scale of 100. Each
dataset uses one fixed prompt template that describes the class in its visual
domain: numbers for MNIST and SVHN, satellite imagery for EuroSAT and RESISC45,
traffic signs for GTSRB, and textures for DTD. Cars and SUN397 use a generic
photo template.

The eight task updates receive equal scaling. Linear and TSV use their dense
merges at this common scale. MOST, TIES, and DARE-TIES use
$\rho=0.1$; MOST uses $B=100$, and DARE-TIES uses drop probability 0.1 with
one mask realization. The merged update is multiplied by 0.2 at construction
and by 2.5 when loaded for evaluation, giving an effective scale of 0.5. The
evaluation batch size is 128.

\begin{center}
\begin{minipage}{\columnwidth}
\centering
\captionof{table}{Recorded stopping steps for the vision adapters used in the
main-paper vision results.}
\label{tab:supp-vision-steps}
\scriptsize
\setlength{\tabcolsep}{6pt}
\begin{tabular}{lrr}
\toprule
Dataset & ViT-B/32 & ViT-L/14 \\
\midrule
MNIST    & 22{,}000 & 28{,}000 \\
EuroSAT  & 12{,}000 & 18{,}000 \\
GTSRB    & 22{,}000 & 20{,}000 \\
SVHN     & 30{,}000 & 30{,}000 \\
RESISC45 & 50{,}000 & 14{,}000 \\
DTD      & 28{,}000 & 14{,}000 \\
Cars     & 24{,}000 & 28{,}000 \\
SUN397   & 12{,}000 & 14{,}000 \\
\bottomrule
\end{tabular}
\end{minipage}
\end{center}

\paragraph{Individual accuracy and normalized scores.}
Table~\ref{tab:supp-vision-expert} reports the accuracy of each single-task
adapter, and Table~\ref{tab:supp-vision-retention} reports the mean per-task
normalized accuracy of each merge relative to these individual adapters.

\begin{table*}[t]
\centering
\caption{Top-1 accuracy (\%) of the individual single-task adapters on the eight vision tasks.}
\label{tab:supp-vision-expert}
\scriptsize
\setlength{\tabcolsep}{5pt}
\begin{tabular}{lrrrrrrrrr}
\toprule
Encoder & MNIST & EuroSAT & GTSRB & SVHN & RESISC45 & DTD & Cars & SUN397 & Avg \\
\midrule
ViT-B/32 & 99.23 & 98.43 & 96.51 & 96.07 & 95.35 & 75.74 & 83.57 & 73.88 & 89.85 \\
ViT-L/14 & 99.32 & 98.52 & 96.87 & 97.04 & 96.21 & 81.97 & 92.86 & 80.46 & 92.91 \\
\bottomrule
\end{tabular}
\end{table*}

\begin{center}
\begin{minipage}{\columnwidth}
\centering
\captionof{table}{Mean per-task normalized accuracy (\%) relative to the individual adapters on the eight
vision tasks.}
\label{tab:supp-vision-retention}
\scriptsize
\setlength{\tabcolsep}{6pt}
\begin{tabular}{lrr}
\toprule
Method & ViT-B/32 & ViT-L/14 \\
\midrule
Task Arithmetic & 79.0 & 89.8 \\
TSV & 78.5 & 90.9 \\
TIES & 75.2 & 85.4 \\
DARE-TIES & 75.7 & 86.0 \\
Linear & 63.4 & 76.3 \\
MOST & \textbf{80.7} & \textbf{91.3} \\
\bottomrule
\end{tabular}
\end{minipage}
\end{center}

\begin{figure*}[!t]
    \centering
    \includegraphics[width=\textwidth]{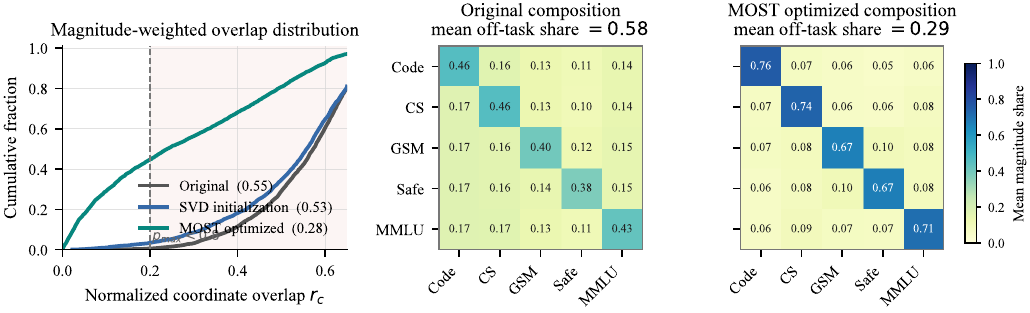}
    \caption{Task-overlap statistics across eight attention weight matrices:
    the cumulative distribution of $r_c$ over sampled coordinates (left) and
    mean task-composition matrices before and after optimization (right).}
    \label{fig:supp-overlap-direct}
\end{figure*}

\section{Additional Analyses}

\subsection{Energy Retention under Different Transformations}

Table~\ref{tab:supp-energy-retention} reports the additional 5\%-density
analysis with standard deviations and sample counts. It covers 35 Llama-3-8B
weight matrices (175 matrix--adapter pairs). The random orthogonal row uses
five draws; each mixed-construction row uses three.

\begin{center}
\begin{minipage}{\columnwidth}
\centering
\captionof{table}{Squared energy retention (\%; mean$\pm$standard deviation)
at 5\% density. The main paper reports the 10\%-density comparison; $n$ counts
matrix--adapter pairs. A dash denotes a setting not evaluated at 5\% density.}
\label{tab:supp-energy-retention}
\scriptsize
\setlength{\tabcolsep}{2pt}
\begin{tabular}{L{0.58\columnwidth}rr}
\toprule
Transformation & Retained energy (\%) & $n$ \\
\midrule
Original parameter space & 34.5$\pm$4.9 & 175 \\
Random orthogonal transformation & 34.2$\pm$4.5 & 875 \\
SVD subspace, random completion & 34.1$\pm$4.4 & 525 \\
Random subspace, Householder QR & 34.4$\pm$4.8 & 525 \\
Direct SVD construction & 100.0$\pm$0.0 & 175 \\
MOST initialization (column-based) & 98.7$\pm$1.5 & 175 \\
MOST optimized & -- & 175 \\
\bottomrule
\end{tabular}
\end{minipage}
\end{center}

\paragraph{Task-separation visualization.}
For the coordinate-level statistic $r_c$, see
Section~\ref{subsec:overlap-properties}.
For the main-paper t-SNE, we sample 300 coordinates without replacement in
proportion to their total five-task magnitude and fit one t-SNE to the pooled
profiles. Colors show $r_c$ and labels show task medians.
Figure~\ref{fig:supp-overlap-direct} gives the empirical CDF and the
composition matrices. Rows identify the largest-magnitude task; columns give
mean task shares. The dashed $r_c=0.2$ line marks coordinates where the
dominant task contributes at least 80\% of the magnitude.

\end{document}